\documentclass[10pt]{article}
\usepackage[letterpaper,top=1in,bottom=1in,left=.875in,right=.875in]{geometry}
\usepackage[T1]{fontenc}
\usepackage{newtxtext,newtxmath}
\usepackage{graphicx,microtype,amsmath,booktabs,tabularx,array,xcolor,caption,hyperref,enumitem,multicol,float,needspace}
\definecolor{ink}{HTML}{182838}
\definecolor{blue}{HTML}{185779}
\definecolor{teal}{HTML}{286D63}
\definecolor{softblue}{HTML}{EDF4F8}
\definecolor{softteal}{HTML}{ECF5F1}
\definecolor{softgray}{HTML}{F1F2F4}
\definecolor{rust}{HTML}{B56B47}
\hypersetup{colorlinks=true,linkcolor=blue,citecolor=blue,urlcolor=blue,pdfauthor={Roy Urbach, Roy Segal, Tehila Pelled, Tomer Fekete},pdftitle={PhysAdapt: A Framework for Physiologically Adaptive Language Models}}
\setlist{nosep,leftmargin=*}
\newcommand{\React}{\operatorname{React}}
\newcommand{\Anticipate}{\operatorname{Anticipate}}
\newcommand{\BCE}{\operatorname{BCE}}

\makeatletter
\renewcommand\section{\@startsection{section}{1}{\z@}{-16pt plus -2pt minus -2pt}{8pt plus 1pt}{\normalfont\fontsize{11}{13}\selectfont\bfseries\color{ink}}}
\renewcommand\subsection{\@startsection{subsection}{2}{\z@}{-12pt plus -2pt minus -1pt}{6pt plus 1pt}{\normalfont\normalsize\bfseries\color{ink}}}
\makeatother
\title{PhysAdapt: A Framework for Physiologically Adaptive Language Models}
\author{Roy Urbach\textsuperscript{*}\and Roy Segal\textsuperscript{*}\and Tehila Pelled\and Tomer Fekete}
\date{}
\makeatletter
\renewcommand{\@maketitle}{%
  \begin{center}
  {\color{ink}\fontsize{14}{17}\selectfont\bfseries\@title\par}
  \vspace{5pt}
  {\normalsize\def\and{\unskip,\space}\@author\par}
  \end{center}}
\makeatother
\begin{document}
\maketitle
\begin{center}
{\small brain.space\quad\textbar\quad \textsuperscript{*}Equal contribution\par}
{\small Correspondence: \texttt{roy.urbach@\{gmail.com, brain.space\}}\par}
\end{center}
\begin{abstract}
\normalsize
Large language models (LLMs) can communicate with remarkable sophistication, yet have limited direct access to how their communication is experienced. Advances in physiological sensing, representation learning and human preference learning offer an opportunity to make them more sensitive to individuals. The challenge is not simply to infer a user's mental state, but to learn how to respond in light of that state and the user's goals. We propose \emph{PhysAdapt}, a conceptual and computational framework using learned physiological representations, or mental tokens, to inform responses and derive additional supervision from reactions. At its core are two complementary reward models: React learns from ratings to estimate feedback after exposure; Anticipate predicts the same evaluations before exposure, using explicit and React-inferred feedback. Together they support adaptive response selection and policy optimization, with the possibility of continual learning from interaction. We outline experiments to evaluate the contributions of these mechanisms. Ultimately, PhysAdapt offers a path toward a more situated form of human--AI alignment, in which language models learn to adapt not only to what users communicate in words, but also to how they experience the interaction.
\end{abstract}
\begin{figure}[H]
\centering
\includegraphics[width=\linewidth,alt={Timeline showing user text, a spoken response, mental tokens before the decision, reaction tokens during exposure, and optional feedback. Anticipate observes conversation, prior mental tokens, and response; React additionally observes the reaction.}]{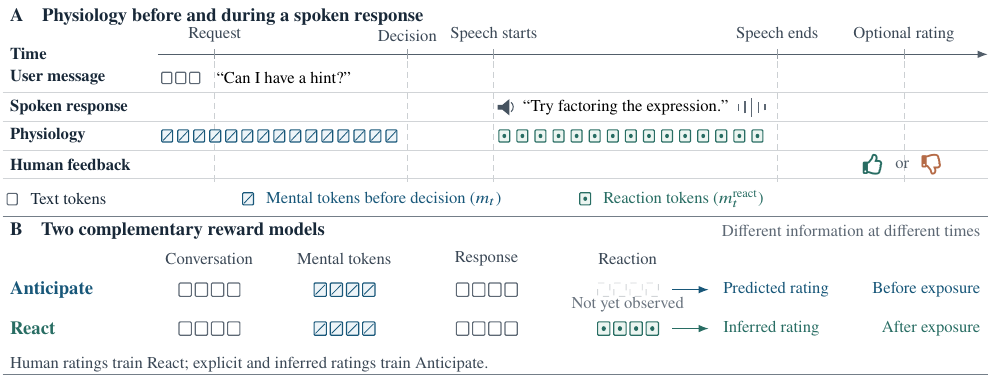}
\caption{\textbf{Physiological context and feedback in PhysAdapt.} A: Mental tokens available before the response can inform its selection or generation; reaction tokens can inform evaluation of the experienced response. B: Anticipate and React predict the same human evaluation using different information. React has access to the actual physiological reaction.}
\label{fig:framework}
\end{figure}
\begin{multicols}{2}
\raggedcolumns
\section{Introduction}
A student struggling with a mathematical problem asks their tutor, ``Can I have a hint?'' A human tutor may notice that the student is absorbed in the challenge and offer a subtle clue, leaving them to discover the next step. On another occasion, seeing the same student grow agitated and frustrated, the tutor may give more explicit guidance. The request is identical, yet the level and clarity of guidance that best serves the student can differ. A language model that sees only the transcript must infer such differences from what is said. Its knowledge of mathematics can be extraordinary while its access to the student's experience remains limited.

The aspiration to make computers sensitive to their users predates LLMs. Affective computing sought to incorporate emotion into human--computer interaction \cite{picard}; physiological computing envisioned bodily measurements as an additional communication channel \cite{fairclough}. Passive brain--computer interfaces extended this idea to naturally occurring brain activity rather than deliberate neural commands \cite{zander}.

Three developments now make this vision particularly compelling: the ability of language models to generate flexible, general-purpose responses \cite{gpt4,gemini}, increasingly reusable representations of physiological signals \cite{stst,glimpse,labram,physioomni}, and techniques for learning desirable behavior from human judgments \cite{christiano,ouyang}. Their convergence offers a way not only to make aspects of a person's experience accessible to a language model, but also to learn how that information should shape its responses.

We introduce \textbf{PhysAdapt}, a conceptual and computational framework that uses physiology both to inform what an LLM says and to learn from how its responses are experienced (Figure~\ref{fig:framework}). We specify learning mechanisms and tests to lay a foundation for a new generation of physiologically adaptive language models.

\section{The alignment objective}
Reinforcement learning from human feedback (RLHF) addresses a difficulty in designing intelligent systems: people can often recognize desirable behavior more readily than they can specify an objective that produces it \cite{christiano}. Human evaluations train a reward model, which in turn guides policy optimization \cite{ouyang}. Without individual conditioning, this process learns preferences aggregated across the population represented in the feedback. Personalized alignment methods account for individual differences by conditioning reward models and policies on learned user representations \cite{li,poddar}.

For adaptive communication, however, what an individual prefers can change with their circumstances and goals. A tired listener may want to unwind or, instead, to regain alertness. Knowing how to bring about a mental change does not establish whether that change is desirable \cite{neuroscaping}. We call the objective of learning what a particular person prefers in their current circumstances \emph{situated individual alignment}. In PhysAdapt, the individual's evaluations of responses provide an initial operational target; physiological information helps the model predict those evaluations rather than defining the target itself.

Initial efforts to incorporate physiological information into language models have pursued two complementary directions --- using physiology as a source of supervision for learning human preferences, and using physiology as contextual information to adapt responses during interaction. In the former, EEG-derived sentiment labels have been used for preference optimization \cite{harada}, gaze features predicted from text have informed reward modeling \cite{gaze}, and observed gaze and mouse trajectories have been used to infer pairwise preferences for policy optimization \cite{chang}. In the latter, multimodal measurements have been used to adapt workplace assistance \cite{rao}, and EEG-derived affective proxies to condition supportive dialogue \cite{iovane}.

A recent proposal to integrate physiological conditioning and reward-based learning is reinforcement learning from brain feedback (RLbF) \cite{kay}. It proposes estimating predefined cognitive dimensions from established EEG correlates, using these estimates both to condition communication and to construct rewards favoring corresponding strategies, such as lower information density under higher workload. Although RLbF allows for learned decoders and future reward formulations, its illustrative objectives specify how communication should relate to cognitive states.

PhysAdapt builds on these directions but connects them through a different learning mechanism. Physiological feedback used for training need not yield a model that adapts to the user's current state, and conditioning on an estimated state does not itself establish which response the individual would prefer. We propose learning two complementary reward models from contextual human evaluations: one interprets reactions to experienced responses, and the other learns from this supervision to anticipate evaluations of possible responses. This retrospective-to-prospective mechanism supports individualized response selection and policy optimization without requiring predefined mental-state categories or manually specified adaptation strategies.

\section{The PhysAdapt framework}
\subsection{Mental tokens}
PhysAdapt can operate on measurements from any combination of physiological sensors, such as EEG electrodes, eye trackers, cardiac monitors, electrodermal sensors and inertial measurement units, as well as cameras and microphones capturing facial expressions and auditory prosody. To incorporate these heterogeneous, temporally evolving observations into a common learning framework, we represent them as sequences of learned vectors, which we refer to as \emph{mental tokens} \cite{mentalai}.

Recent advances in self-supervised learning provide a natural means of obtaining such representations. Foundation models have been developed for EEG \cite{stst,labram}, gaze and pupil dynamics \cite{glimpse}, inertial sensing \cite{imudino}, among other modalities. Moreover, emerging multimodal foundation models enable representations to be learned jointly across sensor modalities \cite{physioomni,xmae}. Together with advances in wearable sensing and representation learning \cite{lsm,wearable}, these developments offer a route toward incorporating mental tokens into everyday human--AI interactions. PhysAdapt is therefore independent of any particular sensor or encoder: its learning mechanisms operate on mental tokens and can benefit from continued advances in their quality and availability.

\subsection{Physiological context and feedback}
At turn $t$, the model observes the conversational context $c_t$ and the mental tokens $m_t$ available before choosing a response $a_t$. During exposure, the user's physiology yields reaction tokens $m_t^{\mathrm{react}}$; an explicit evaluation $r_t$ may follow (Figure~\ref{fig:framework}A). On the next turn, these reactions become part of the user's physiological history.

Prior mental tokens help us \emph{anticipate} which response the user might prefer, while their physiological \emph{reaction} provides an additional source of feedback about the response they experienced.

\section{Learning to adapt}
At the core of PhysAdapt are two complementary reward models: React estimates how users evaluate responses they have experienced, drawing on their physiological reactions, while Anticipate predicts these evaluations before responses are delivered (Figure~\ref{fig:framework}B). Together, they enable us to learn from interactions with individual users and translate this knowledge into adaptive response selection and generation. We outline tests on held-out users and sessions to assess each capability.

\subsection{React: Physiological feedback estimation}
To learn what a physiological reaction tells us about a response, we propose recording conversations with synchronized physiology and soliciting evaluations on a randomly selected subset of turns. For illustration, we use binary ratings of helpfulness, $r_t\in\{0,1\}$; graded judgments and preference comparisons are also possible. Reaction windows are defined relative to exposure and exclude rating-related activity.

React predicts the evaluation from the conversation, prior mental tokens, response and reaction:
\begin{equation}
 \hat r_t=\React(c_t,m_t,a_t,m_t^{\mathrm{react}}).
 \label{eq:react}
\end{equation}
For binary ratings, its output is the estimated probability of a positive evaluation. We train it on explicitly rated turns by minimizing
\begin{equation}
 \mathcal L_{\mathrm R}=\mathbb E_{\text{rated}}[\BCE(r_t,\hat r_t)],
 \label{eq:reactloss}
\end{equation}
where $\BCE$ denotes binary cross-entropy.

Once trained, React can estimate feedback on unrated responses. Its reliability must be tested: behavioral feedback has yielded stronger results for pairwise preferences than single-response ratings \cite{chang}, and EEG-based judgment decoding varies with the kind of judgment \cite{gherman}.

\noindent\textbf{Empirical validation.} Train matched reward models with and without reaction tokens, holding the conversation, prior mental tokens and response fixed. Compare log loss and calibration on the same held-out explicit ratings.

\subsection{Anticipate: Prospective reward modeling}
React estimates how a response was received, but by then it is too late to choose that response. We would instead like to evaluate alternative responses generated by an LLM, which we call candidates, before the user experiences them. For a candidate $a$, $\Anticipate(c_t,m_t,a)$ predicts the probability of a positive evaluation given the information available at decision time. Unlike React, it cannot observe the actual reaction and must average over the reactions the candidate might elicit.

Anticipate could learn from explicit ratings alone, but capturing how preferences vary across users, circumstances and responses may require substantial supervision. React can label recorded but unrated interactions.

We define the target
\begin{equation}
 \tilde r_t=\begin{cases}
 r_t, & \text{if a rating is available},\\
 \hat r_t, & \text{otherwise},
 \end{cases}
 \label{eq:target}
\end{equation}
and minimize
\begin{equation}
 \mathcal L_{\mathrm A}=\mathbb E\big[\BCE(\tilde r_t,
 \Anticipate(c_t,m_t,a_t))\big].
 \label{eq:loss}
\end{equation}
Here React acts as a teacher with privileged information \cite{vapnik,lopez}: it observes the actual reaction, which Anticipate cannot access at decision time. Its probabilistic estimates can provide richer supervision than binary labels alone, as in knowledge distillation. Inferred labels, however, are not independent human judgments and may be down-weighted or excluded when unreliable.

\noindent\textbf{Empirical validation.} Compare Anticipate with a matched predictor without mental tokens on held-out ratings, using identical training targets and conventional user information. Separately, compare explicit-only, reaction-free pseudo-label and React-augmented training at the same rating budget.

\subsection{Adaptive response selection}
Anticipate enables physiological adaptation without retraining the generator. An LLM proposes a set of candidate responses $\mathcal A_t$; Anticipate scores each using the conversation and current mental tokens. The system selects
\begin{equation}
 a_t^*=\underset{a\in\mathcal A_t}{\arg\max}\;
 \Anticipate(c_t,m_t,a).
 \label{eq:selection}
\end{equation}
Candidates can be sampled from the LLM or deliberately generated to span different strategies. For the student asking for a hint, a subtle clue, a guided step and a more explicit explanation offer different levels of guidance while preserving factual accuracy. Such diversity gives Anticipate meaningful alternatives.

\begin{figure}[H]
\centering
\includegraphics[width=\linewidth,alt={Two plots of approval probability for a subtle hint and a guided step across states A and B. In the first, the subtle hint remains preferable; in the second, the preferred hint changes between states. Values are illustrative.}]{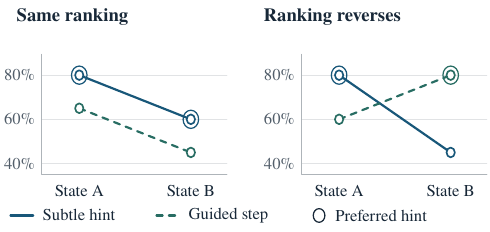}
\caption{\textbf{When does physiology improve selection?} Illustrative approval probabilities for two hints across two user states. Only on the right does the preferred hint change. These are not experimental results.}
\label{fig:ranking}
\end{figure}

More accurate reward predictions need not produce better choices. If frustration lowers approval of every hint while preserving their ranking, the same hint remains preferable. Physiology can improve selection when it reveals changes in which response the user prefers (Figure~\ref{fig:ranking}).

\noindent\textbf{Empirical validation.} Generate diverse hints with a fixed LLM. Randomly assign tutoring encounters to selectors using text alone, current mental tokens or earlier tokens from the same user. Match candidate sets, user information and supervision; compare ratings of delivered hints and subsequent task performance.

\subsection{Adaptive policy optimization}
Instead of selecting among responses from a fixed generator, we can train the generative policy itself to use physiological information:
\begin{equation}
 a_t\sim\pi(\cdot\mid c_t,m_t).
 \label{eq:policy}
\end{equation}
The policy could access mental tokens through input projections or cross-attention, adapting to new users without separate parameters for each person.

As an illustrative turn-level RL objective, we maximize expected human-grounded reward while limiting deviation from an initial policy $\pi_0$. For a fixed distribution of pre-response contexts and a reward signal $U_t$ (options described below),
\begin{equation}
 J(\pi)=\mathbb E\left[U_t-\beta\log
 \frac{\pi(a_t\mid c_t,m_t)}{\pi_0(a_t\mid c_t,m_t)}\right].
 \label{eq:rl}
\end{equation}
We average over contexts, sampled responses and, when used, actual reactions. The coefficient $\beta$ controls regularization; the reference policy may ignore physiology.

The two reward models provide complementary ways to obtain $U_t$. For experienced responses, we can use explicit evaluations where available and React's estimates otherwise ($U_t=\tilde r_t$). Previously recorded interactions can thus support offline policy learning using methods appropriate for logged data. For hypothetical responses, we instead use $U_t=\Anticipate(c_t,m_t,a_t)$. As in conventional reward-model-based RLHF, the policy can generate new responses computationally and be optimized against their predicted evaluations without requiring new human participation.

New experienced responses can also provide rewards through React, enabling online RL and continual policy improvement. EEG error-related potentials elicited by incorrect robot actions have previously served as implicit rewards for learning gesture--action mappings \cite{kim}. PhysAdapt extends this principle to contextual evaluations of open-ended linguistic responses, potentially complementing learning from naturally occurring linguistic feedback \cite{chen}. Periodic explicit judgments can recalibrate React and help detect reward overoptimization \cite{gao}. Continual learning is optional: a fixed policy can still adapt to changing circumstances.

Adaptive generation and selection can also be combined: the physiologically conditioned policy proposes responses suited to the individual, and Anticipate ranks these proposals to select the most appropriate.

\noindent\textbf{Empirical validation.} Train policies from the same LLM, independently varying physiological conditioning and React-augmented supervision; match data and rating budgets and include a reaction-free pseudo-label control. Offline, use teacher forcing to test for higher mean per-token log-likelihood of held-out approved replies and lower log-likelihood of disapproved replies relative to matched text-only policies. Then randomly assign new users to policies without reranking, comparing ratings, task performance and independently assessed correctness. Likelihood alone cannot establish improved interaction.

\section{Discussion}
PhysAdapt addresses the question raised by our tutoring example: can a language model learn when a particular person would benefit from a different response than the one suggested by conversational information alone? By connecting physiological conditioning with learning from reactions, we propose a computational approach to this question, whose effectiveness remains to be established empirically. If successful, it could enable more ``empathetic'' language models in the functional sense of being sensitive and responsive to individuals, without implying subjective emotional experience.

\subsection{Implementation and empirical challenges}
Whether the framework succeeds depends first on the information captured by mental tokens. Physiological observations are noisy and influenced by factors unrelated to the interaction; their incremental value over language and conventional personalization may vary across tasks, sensors and populations. PhysAdapt specifies model inputs and learning objectives rather than architectures, allowing these possibilities to be investigated with different encoders and reward models. One possible implementation of React and Anticipate is a Transformer that jointly processes textual and mental tokens projected into a compatible embedding space, with reaction tokens available only to React.

Even informative physiological representations must be interpreted in light of reliable human feedback. Voluntary ratings could make feedback collection less intrusive, but may require modeling willingness to respond alongside the evaluations themselves. Inferred ratings must be validated against independent human judgments, particularly as the policy changes during continued learning.

Another source of variation is the user's general tendency to approve of responses. A frustrated student may be less inclined to approve of any hint. To assess improvement relative to expectations, we could estimate approval under a reference LLM,
\[
 b_t=\mathbb E_{a\sim\pi_0(\cdot\mid c_t)}[\Anticipate(c_t,m_t,a)],
\]
and center rewards as $U_t-b_t$. Alternatively, a separate predictor could learn this expectation directly from conversational and physiological history, with individual calibration. Such a baseline may reduce policy-gradient variance without changing the expected turn-level gradient or candidate rankings; it does not itself correct rating bias.

\subsection{Conversation-level objectives}
Even an accurate reward model is limited by what its target measures. A student may approve of two hints while preferring one, or appreciate a hint that contributes little to learning. Graded judgments, preference comparisons and independent measures of task performance could complement binary helpfulness.

Individual ratings also overlook the experience created by a sequence of responses. Consider a student who wants to remain intellectually challenged without becoming overwhelmed. Giving away a solution might earn immediate approval but undermine that goal. Instead, the tutor could adjust the level and timing of guidance as the student's state evolves.

If engagement and cognitive overload can be reliably estimated from mental tokens, this goal could be expressed in terms of \emph{acceptance ranges}: for example, keeping the estimated probability of engagement above a chosen threshold and that of overload below another. A reward could reflect the proportion of time spent within both ranges, assigning credit to earlier responses for their later effects. The ranges should reflect individual goals: a user seeking intellectual stimulation may prefer a different level of engagement from one seeking to unwind. Whole-conversation evaluations could test whether optimizing these objectives serves users better than immediate approval alone.

\subsection{Responsible adaptation}
The ability to shape a user's experience makes the choice of objectives especially important. Interactions can themselves change the preferences by which they are later evaluated \cite{neuroscaping}; immediate satisfaction alone cannot establish whether those changes served the person. Physiological adaptation must therefore serve users' goals rather than exploit vulnerability or maximize engagement at their expense, and remain subject to truthfulness, safety and user autonomy.

That autonomy also requires control over physiological data. Consent to measurement, immediate personalization and retention for training should be separate and revocable, supported by appropriate data minimization and security. Users should be able to decline sensing or adaptation and continue interacting.

\section{Conclusion}
PhysAdapt offers a concrete way to pursue the longstanding vision of computers sensitive to their users: use mental tokens to anticipate preferences, learn from reactions and translate that feedback into adaptive communication. If these capabilities prove effective, alignment could extend beyond learning what people generally prefer to learning how to communicate with a particular person in their evolving circumstances.

\end{multicols}
\end{document}